\PassOptionsToClass{a4paper}{IEEEtran}
\documentclass[conference]{IEEEtran}
\IEEEoverridecommandlockouts
\newif\ifshowfunding
\showfundingtrue
\newcommand{\fundingnote}{\ifshowfunding
\thanks{Emmanuel Olowe is sponsored by Keysight Technologies, United States. We thank Doug Baney at Keysight Technologies and OpenAI's Academic Programme for supporting this work.}\fi}
\usepackage[T1]{fontenc}
\usepackage{amsmath,amssymb}
\usepackage{booktabs,cite}
\usepackage[hyphens]{url}
\usepackage{graphicx,tikz}
\usetikzlibrary{arrows.meta}
\definecolor{ink}{HTML}{243746}
\definecolor{accent}{HTML}{176B71}
\definecolor{wash}{HTML}{D9EEEB}
\definecolor{gridline}{HTML}{A9B8C0}
\tikzset{
  bench/.style={x=1cm,y=1cm,font=\fontfamily{phv}\fontsize{8.3}{10}\selectfont,
    line width=.72pt,text=ink,
    every node/.style={align=center,inner sep=1.3pt}},
  component/.style={draw=ink,fill=white,minimum height=.77cm},
  signal/.style={draw=ink,-{Stealth[length=1.6mm]},line width=.82pt},
  tag/.style={anchor=west,font=\fontfamily{phv}\fontsize{8.3}{10}\selectfont\bfseries},
  axisline/.style={draw=ink,line width=.55pt},
  guide/.style={draw=gridline,line width=.4pt}}

\newcommand{\figfile}[1]{\input{figures/#1}}
\newcommand{\trackdata}[5]{%
  \expandafter\def\csname checks#1#2\endcsname{#3}%
  \expandafter\def\csname codes#1#2\endcsname{#4}%
  \expandafter\def\csname completed#1#2\endcsname{#5}}
\newcommand{\modeldata}[2]{\expandafter\def\csname model#1\endcsname{#2}}
\newcommand{\abdata}[4]{%
  \expandafter\def\csname totals#1\endcsname{%
    & #2 & #3 & #4}}
\newcommand{\coverage}[2]{}
\newcommand{\benchrow}[1]{\csname totals#1\endcsname & \csname completed#1C\endcsname}
\newcommand{\noresult}{Incomplete, not graded}
\newcommand{\taskchecks}[4]{%
  \expandafter\def\csname grid#1#2\endcsname{#3}%
  \expandafter\def\csname joint#1#2\endcsname{#4}}
\trackdata{m4}{A}{23/1,22/1,22/2}{SSFFSSSSSSSSSSFSSSFSSSSS}{20}
\taskchecks{m4}{A}{MMFMMMMMMMMMMMMMMMMMMMMM,MMFMMMMMMMMMMMMMMMFMMMMM,MMMMMMMMMMFMMMFMMMMMMMMM}{n/a}
\trackdata{m4}{B}{16/8,9/12,6/1,12/1,3/2,14/0}{FESFFSFFSFFFFFFFFFFFFFFF}{3}
\taskchecks{m4}{B}{MMMFFMFMMFFFMFMMMMMMFMMM,FFMMFMMMMMMMFFFFFFFFFFFF,MFMFFMFFMFFFFFFMMUUFFFUU,FMFMMMFMMFFFMFFMFFFMMMFM,FFFFFFFFFFFFFFFFFMMFFFFM,FFMFFMMFFMFMMMMMFMFMMFMM}{3,2,1,1}
\trackdata{m4}{C}{12/12,12/9,10/0,4/2,4/0,6/0,18/1}{FFFFEFEFFFFFEFEFFFFFFFFF}{0}
\modeldata{m4}{Distilled 4B ($s=0.70$)}
\abdata{m4}{23}{1}{32}
\coverage{m4}{all three tracks}
\trackdata{q4}{A}{18/6,20/2,22/1}{FSFSSSFSFSFSSSFSFSFSFSSS}{15}
\taskchecks{q4}{A}{MMFMMMFMFMMMMMFMFMMMFMMM,MMFMMMFMMMFMMMMMMMFMMMMM,FMMMMMMMMMFMMMMMMMMMMMMM}{n/a}
\trackdata{q4}{B}{4/20,0/4,1/0,14/0,3/0,3/0}{FFFFFFFFFEEFFEEFFEFFFFFE}{0}
\taskchecks{q4}{B}{MFFFFFFFFFFFFFFMMFFFFFFM,FFFFFFUFFFFFFFFFFFFFFFFF,FFFUMFFFFFFFFUUFFUFUFFFF,MFFMMMMFFFFFFMMFMMMMMMMF,FFFMFFFFFFFFFMMFFFFFFFFF,FFFFMFMFFFFFFFFMFFFFFFFF}{0,0,0,0}
\trackdata{q4}{C}{2/22,2/1,1/1,1/0,0/0,0/0,3/0}{EFFFFFFFEEFEFEEFEFFFEEEF}{0}
\modeldata{q4}{Stock 4B}
\abdata{q4}{15}{6}{108}
\trackdata{m9}{A}{24/0,22/2,23/0}{SSFFSSSSSSSSSSSSSSFSSSSS}{21}
\taskchecks{m9}{A}{MMMMMMMMMMMMMMMMMMMMMMMM,MMFMMMMMMMMMMMMMMMFMMMMM,MMFMMMMMMMMMMMMMMMMMMMMM}{n/a}
\trackdata{m9}{B}{10/14,19/3,12/2,17/3,8/2,19/0}{SFSFFFFSFFFFFFFFFFFFFFFF}{3}
\taskchecks{m9}{B}{MFMFFFFMFFMFMMFFFMMFMMFF,MMMMMMMMMMMMMFFFMMFMMFMM,MMMMMMFMMMFFUUMFFUUMUMUF,MMMMMMMFMFFFMMMMMFFMFMMM,FFFFFMFFFFFFMFMFFMMMFFMM,MMMMMMMMMFFMMMMMFFMMMMMF}{10,8,8,2}
\trackdata{m9}{C}{n/a}{n/a}{incomplete}
\modeldata{m9}{Distilled 9B ($s=0.65$)}
\abdata{m9}{24}{0}{19}
\coverage{m9}{Tracks A and B}
\trackdata{q9}{A}{21/3,21/2,22/1}{FSFSSSFSFSFSSSSSSSSSSSFS}{18}
\taskchecks{q9}{A}{MMMMMMFMFMMMMMMMMMMMMMFM,MMFMMMFMMMFMMMMMMMMMMMMM,FMMMMMMMMMMMMMMMMMMMMMFM}{n/a}
\trackdata{q9}{B}{6/18,1/6,8/0,14/0,6/0,7/0}{FFFFFFFFFFFFFFEFFFFFEFFF}{0}
\taskchecks{q9}{B}{FFFFMFFFFMFFFFFMMFMMFFFF,UFFFFFUFFFFFFFFFFFFFFFFM,MMMMMMFFFFFFUUMFFFFFMFUF,FMFMMMMFMFMFMMMFFMMFFMMF,MFFFMFFFFFFFMMMFFFFFFFMF,MFFFMMFMMFMFFFFFFMFFFFFF}{0,0,0,0}
\trackdata{q9}{C}{4/20,5/4,3/0,7/0,0/0,6/0,4/0}{FFEFEFFFFFFFFFEFFFFEEFFE}{0}
\modeldata{q9}{Stock 9B}
\abdata{q9}{18}{2}{22}
\trackdata{q35}{A}{24/0,24/0,24/0}{SSSSSSSSSSSSSSSSSSSSSSSS}{24}
\taskchecks{q35}{A}{MMMMMMMMMMMMMMMMMMMMMMMM,MMMMMMMMMMMMMMMMMMMMMMMM,MMMMMMMMMMMMMMMMMMMMMMMM}{n/a}
\trackdata{q35}{B}{24/0,15/9,23/0,22/1,21/0,18/3}{SSSSSFSSSSSSFSFFSFEFFESF}{14}
\taskchecks{q35}{B}{MMMMMMMMMMMMMMMMMMMMMMMM,MMMMMFMMMMMMFMFFMFFFFMMF,MMMMMMMMMMMMMMMMMMMMFMMM,FMMMMMMMMMMMMMFMMMMMMMMM,FMMMMMMMMMMMMMFMMMMMFMMM,FMFMMMMFMMMMMMFMMMFMMFMM}{15,14,11,11}
\trackdata{q35}{C}{24/0,20/4,23/0,21/2,21/0,21/0,23/0}{SFSSSSSSFSSFSSFSFSSSFSSS}{18}
\modeldata{q35}{Qwen4-35B-A3B}
\abdata{q35}{38}{2}{97}
\trackdata{luna}{A}{24/0,24/0,24/0}{SSSSSSSSSSSSSSSSSSSSSSSS}{24}
\taskchecks{luna}{A}{MMMMMMMMMMMMMMMMMMMMMMMM,MMMMMMMMMMMMMMMMMMMMMMMM,MMMMMMMMMMMMMMMMMMMMMMMM}{n/a}
\trackdata{luna}{B}{22/2,23/1,23/0,23/0,24/0,24/0}{SSSFSSSSSSSSSSSSSSSSSSSS}{23}
\taskchecks{luna}{B}{MMMMMMMMMMMMFFMMMMMMMMMM,MMMFMMMMMMMMMMMMMMMMMMMM,MMMFMMMMMMMMMMMMMMMMMMMM,MMMFMMMMMMMMMMMMMMMMMMMM,MMMMMMMMMMMMMMMMMMMMMMMM,MMMMMMMMMMMMMMMMMMMMMMMM}{23,23,23,21}
\trackdata{luna}{C}{13/11,24/0,24/0,24/0,24/0,24/0,24/0}{SSSSSSSSSSSSSSSSSSSSSSSS}{24}
\modeldata{luna}{GPT-6 Luna}
\abdata{luna}{47}{0}{6}

\newcommand{\datacaption}{The teacher demonstrated measurement procedures in simulation. A controller checked commands, readings, results and shutdown. We combined verified procedures with interpretation exercises and dialogues. Both students learned by imitation alone, with less weight per token in longer reasoning passages. We then scaled the adapters without retraining.}
\newcommand{\benchcaption}{The agent can revise its program after reading the instruments. The controller records the exchange independently. Each track has 12 tasks per connection.}
\newcommand{\devcaption}{Distilled 4B at two strengths on 22 bench tasks. On task 049 the run at $s=0.70$ ended normally but failed grading.}
\newcommand{\sweepcaption}{Stalls rose toward full strength in all three sweeps. The red band marks the performance cliff after two epochs at 4B. Dotted segments join points tested under different settings.}
\newcommand{\mapcaption}{Distilled 9B ($s=0.65$) met both setup and acquisition checks on ten of 24 Track B tasks and all five checks in the bars on two. Triangles mark the most frequent first failure, including ties. The bars accumulate checks from left to right. Completion follows each task's requirements.}

\usepackage[draft,bookmarks=false]{hyperref}
\hypersetup{
pdftitle={Sim-to-Real Distillation and Adapter Scaling for Autonomous Laboratory Agents}, pdfauthor={Emmanuel A. Olowe and Danial Chitnis}}
\title{Sim-to-Real Distillation and Adapter Scaling for Autonomous Laboratory Agents\fundingnote}
\author{\IEEEauthorblockN{Emmanuel A. Olowe}
\IEEEauthorblockA{\textit{School of Engineering} \\
\textit{The University of Edinburgh}\\
Edinburgh, UK \\
e.a.olowe@sms.ed.ac.uk}
\and
\IEEEauthorblockN{Danial Chitnis}
\IEEEauthorblockA{\textit{School of Engineering} \\
\textit{The University of Edinburgh}\\
Edinburgh, UK \\
d.chitnis@ed.ac.uk}
}

\begin{document}
\bstctlcite{compactnames}
\maketitle

\begin{abstract}
Measurement automation is a long-horizon task in which later steps depend on earlier instrument states and readings. An autonomous agent must verify instrument identity, match load, range and time base to the signal, allow circuits to settle, acquire fresh readings after each change and safely disable all outputs. A wrong load setting or a stale waveform can invalidate subsequent measurements even when the final report appears plausible. Small language models can run on laboratory hardware, yet they lack the instrumentation knowledge of frontier models and drift over long procedures. Distilling from a larger teacher transfers procedural skills, but distilled models struggle to recover from errors, and backtracking in their reasoning spirals into loops. We fine-tuned Qwen3.5 models with 4 and 9 billion parameters on the teacher’s procedures verified by execution in simulation, then applied post-training adapter scaling to weaken the learned weight update without retraining. In simulation, moderate scaling improved task completion. At full adapter strength we found a performance cliff as stalls rose sharply and completions fell. We then evaluated the models on real instruments. On a 22-task bench subset, 4B stalls fell from 13 at full strength to 3 at 70\%, and runs ending in call loops fell from 9 to 1. Across 24 measurement tasks, correct setups rose from 0 to 9 at 4B and from 1 to 19 at 9B. Across 48 control and measurement tasks, completions rose from 15 to 23 at 4B and from 18 to 24 at 9B.
\end{abstract}

\ifdefined\pdfglyphtounicode\pdfglyphtounicode{radicalBig}{221A}\fi

\setcounter{dbltopnumber}{2}
\renewcommand{\dbltopfraction}{.85}
\section{Introduction}
Measurement automation is a long-horizon task because each reading depends on earlier settings and can guide the next step. To measure filter gain from 400 to 600~kHz, an agent verifies each instrument's model and serial number before writing, then powers the filter from two 5~V rails limited to 50~mA each. Once the rails settle, the agent must set the generator for a high-impedance load to deliver 0.4~V peak-to-peak. With the same physical load, selecting $50~\Omega$ instead nearly doubles the voltage~\cite{edu33210}.

To resolve the waveforms, the agent matches probe settings to the direct connections and chooses a time base that displays complete cycles. Too wide a voltage range sacrifices resolution, whereas clipped peaks require a wider range and a new acquisition.

To change frequency, the agent disables the generator output, changes the setting, restores the signal and waits for settling. A stopped oscilloscope can still return the previous waveform, yielding a plausible but invalid gain if paired with a fresh input. The agent must therefore digitize both signals again and compare the output-to-input amplitude ratio, including uncertainty, with the limits. Even if acquisition fails, it must disable the generator output and both rails and verify shutdown.

Language models advise microscope users~\cite{afm} and write measurement code in our earlier system, LABIIUM~\cite{labiium}. Large models also operate atomic force microscopes~\cite{mandal} and other instruments~\cite{xie}. In the RF Instrument Agent, the model interprets requests and plans tasks, while deterministic software controls the instrument~\cite{rfia}. Long procedures~\cite{horizon} and feedback from simulated instruments~\cite{labos} still challenge leading agents. We use instrument logs to test whether small local models can carry out entire procedures on real instruments.

For laboratories to run small models on their own computers, the models need specialist skills. Distillation trains them to imitate a larger teacher~\cite{hinton}. In mathematics tests with earlier models of up to three billion parameters, stronger teachers and longer reasoning gave inconsistent gains~\cite{lismall}, and errors accumulated over long solutions~\cite{luovalley}.

Distilled models can repeat passages even when their teachers rarely do~\cite{pipis}, and agents can repeat actions without progress~\cite{cao}. On the bench, either pattern can prevent acquisition and shutdown. A stall is a run that reached its time limit or its limit on generated text.

\setlength{\dbltextfloatsep}{8pt plus 1pt minus 1pt}
\setlength{\textfloatsep}{6pt plus 1pt minus 1pt}
\setlength{\abovecaptionskip}{4pt}
\begin{figure*}[t]
\centering
\resizebox{\textwidth}{!}{\input{figures/fig1_data_generation.tex}}
\caption{\datacaption}
\label{fig:data}
\end{figure*}
We trained Qwen3.5-4B and Qwen3.5-9B~\cite{q35,q9} to imitate procedures verified in simulation (Fig.~\ref{fig:data}). We call the original models Stock and the trained models Distilled. An epoch is one pass through the training data. Adapter strength sets the fraction of the learned change applied to the model's weights.

On 61 simulated tasks, Stock 4B completed 18 and stalled on two. After two epochs, Distilled 4B completed 33 and stalled on five at 70\% strength. At full strength under different test settings, completions fell to 22 and stalls rose to 18. We call this sharp fall in completions as stalls rise a \emph{performance cliff}. The data do not locate a threshold.

The 72 physical tasks cover instrument control (Track~A), prescribed measurements (Track~B) and agent-designed investigations (Track~C). The agents used the same driver calls as in simulation (Fig.~\ref{fig:bench}). Independent logs of commands and replies showed that on the 24 Track~B tasks, correct setups rose from zero to nine at 4B and from one to 19 at 9B. Distilled 9B combined correct setup with valid readings on ten tasks, compared with none for Stock 9B.

\section{Distillation and adapter scaling}
\subsection{Training data selection}
The teacher, Qwen4-35B-A3B~\cite{q4}, read the request and driver guide, then wrote and ran Python code using PyTestLab~\cite{pytestlab}. A controller admitted a demonstration only after checking commands, readings, results and shutdown in simulation (Fig.~\ref{fig:data}). No language model judged the demonstrations.

We kept up to eight successful runs per task family, grouping sweeps that differed only in frequency. Each epoch used 2,528 procedures from 434 families, 160 interpretation exercises and 400 dialogues.

\begin{figure*}[t]
\centering
\begin{tikzpicture}[bench,y=1.10cm,line cap=round,line join=round,
 device/.style={draw=ink,fill=black!4,rounded corners=1.1pt},
 wire/.style={draw=ink,line width=.75pt},
 patharrow/.style={wire,-{Stealth[length=1.5mm]}},
 agentstep/.style={device,minimum height=.76cm,minimum width=2.27cm}]
\node[tag] at (0,4.87) {(a) Agent};
\node[agentstep] (r) at (1.17,4.19) {Read request\\and driver guide};
\node[agentstep,fill=wash] (p) at (3.99,4.19) {Edit and run\\Python};
\node[agentstep] (d) at (6.88,4.19) {PyTestLab\\drivers};
\node[agentstep] (b) at (6.88,3.00) {Connect to\\(b) or (c)};
\node[agentstep,fill=wash] (a) at (3.99,3.00) {Read settings\\and signals};
\node[agentstep] (o) at (1.17,3.00) {Switch off\\Verify and close};
\draw[patharrow] (r)--(p);\draw[patharrow] (p)--(d);
\draw[patharrow] (d)--(b);\draw[patharrow] (b)--(a);
\draw[patharrow] (a)--(p);\draw[patharrow] (a)--(o);
\draw[guide] (0,2.31)--(8.12,2.31);
\node[tag,fill=white] at (3.2,2.31) {Controller and review};
\node[agentstep] (v) at (1.17,1.61) {Read outputs\\before cleanup};
\node[agentstep,fill=wash] (g) at (3.99,1.61) {Record replies\\and shutdown};
\node[agentstep] (l) at (6.88,1.61) {Program and\\transactions};
\draw[patharrow] (o)--(v);\draw[patharrow,dashed] (b)--(l);
\draw[patharrow] (v)--(g);\draw[patharrow] (l)--(g);
\node[agentstep,fill=wash] (complete) at (3.99,.46) {Completed};
\draw[patharrow] (g.south)--(complete.north);
\draw[guide] (8.41,.04)--(8.41,4.96);
\begin{scope}[xshift=8.68cm]
\newcommand{\instrument}[3]{\begin{scope}[shift={(#1,#2)}]
 \draw[device] (-.83,-.34) rectangle (.83,.34);
 \draw[wire,fill=white] (-.72,-.24) rectangle (.20,.24);
 \foreach \x in {.38,.61} \foreach \y in {-.15,.14}
   \draw[wire,fill=white] (\x,\y) circle (.067);
 \ifnum#3=0
  \draw[accent] (-.66,0) sin (-.46,.16) cos (-.26,0) sin (-.06,-.16) cos (.14,0);
 \else\ifnum#3=1
  \draw[guide] (-.72,0)--(.2,0) (-.26,-.24)--(-.26,.24);
  \draw[accent] (-.68,-.13)--(-.55,-.13)--(-.52,.13)--(-.28,.13)--(-.25,-.13)--(-.04,-.13)--(-.01,.13)--(.13,.13);
 \else
  \node at (-.26,0) {\fontsize{9}{10}\selectfont$\pm5$ V};
 \fi\fi
\end{scope}}
\node[tag] at (0,4.87) {(b) Coaxial loopback};
\instrument{1.05}{4.23}{0}
\instrument{7.77}{4.23}{1}
\draw[patharrow] (1.88,4.23)--node[above]{Coaxial cable} node[below]{High impedance} (6.94,4.23);
\node at (1.05,3.64) {EDU33212A Ch.~2};
\node at (7.77,3.64) {DSOX1204G Ch.~3};
\draw[guide] (0,3.36)--(8.88,3.36);
\node[tag] at (0,3.13) {(c) Powered filter};
\instrument{1.05}{1.29}{0}
\node at (1.05,.68) {EDU33212A Ch.~1};
\instrument{4.10}{2.72}{2}
\node[anchor=west] at (5.02,2.72) {EDU36311A};
\draw[patharrow] (4.10,2.38)--(4.10,1.66);
\draw[wire,fill=wash] (3.40,.93) rectangle (4.80,1.65);
\foreach \x in {3.51,4.69} \foreach \y in {1.04,1.54}
 \draw[wire,fill=white] (\x,\y) circle (.037);
\draw[wire,fill=white] (3.89,1.12) rectangle (4.31,1.46);
\foreach \y in {1.18,1.29,1.40} \draw[wire] (3.72,\y)--(3.89,\y) (4.31,\y)--(4.48,\y);
\node at (4.10,.68) {DC675C};
\instrument{7.77}{2.07}{0}
\instrument{7.77}{.64}{0}
\node at (7.77,2.67) {MXR404A};
\node at (7.77,.055) {DSOX1204G};
\draw[patharrow] (1.88,1.29)--node[above]{Input}(3.40,1.29);
\draw[wire] (4.80,1.29)--(5.57,1.29);
\draw[patharrow] (5.57,1.29)|-(6.94,2.07);
\draw[patharrow] (5.57,1.29)|-(6.94,.82);
\node at (6.22,2.28) {Ch.~1};
\node at (6.27,1.10) {Ch.~1};
\draw[patharrow] (2.57,1.29)|-(6.94,.43);
\node at (6.22,.16) {Ch.~2};
\foreach \x in {2.57,5.57}\fill[ink] (\x,1.29) circle (1.35pt);
\end{scope}
\end{tikzpicture}\par\nointerlineskip
\caption{\benchcaption}
\label{fig:bench}
\end{figure*}

\subsection{Stall detection and adapter selection}
A tool call asks the system to perform an operation, such as reading a file. Distilled 4B sometimes stalled while repeating text or calls (Fig.~\ref{fig:scaling}(a)). We counted a call loop when the last six or more calls repeated a sequence of one to four operations. The sequence had to recur for at least two full cycles with identical inputs for each corresponding call.

Low-rank adaptation~\cite{lora} holds the original weights $W_0$ fixed and learns a change $\Delta W$ called an adapter. We scaled the learned change after training~\cite{ilharco,scale}. At strength $s$, the weights are
\begin{equation}
 W = W_0 + s\,\Delta W .
 \label{eq:scale}
\end{equation}
At $s=0.70$ the model uses 70\% of the learned change. Setting $s=0$ restores the stock model and $s=1$ applies the full change.

\begin{figure*}[t]
\centering
\begin{tikzpicture}[bench,yscale=1.22,line join=round,
  heading/.style={tag,anchor=center},
  action/.style={draw=ink,rounded corners=1.1pt,minimum height=1.02cm,
                 minimum width=4.46cm,fill=black!4},
  taskid/.style={font=\fontfamily{phv}\fontsize{8.2}{9}\selectfont}]
\def\fullCalls{274}
\def\fullRepeats{\fill[ink] (158,-.18) rectangle (160,.18);\fill[ink] (169,-.18) rectangle (178,.18);\fill[ink] (183,-.18) rectangle (274,.18);}
\def\loopStart{183}
\def\exampleID{049}
\def\readCount{91}
\def\taskCount{22}
\def\fullS{1.0}
\def\scaledS{0.70}
\def\fullStalls{13}
\def\fullLoops{9}
\def\scaledStalls{3}
\def\scaledLoops{1}
\def\fullModel{Distilled 4B ({\fontsize{9}{10}\selectfont$s=\fullS$})}
\def\scaledModel{Distilled 4B ({\fontsize{9}{10}\selectfont$s=\scaledS$})}
\begin{scope}[yshift=1.44cm,y=.95cm]
\node[tag] at (0,7.46) {(a) Task \exampleID. Compare two estimates of peak-to-peak voltage};
\node[anchor=east] at (18.10,7.46) {The two runs encountered different errors.};
\draw[guide] (0,7.14)--(18.10,7.14);
\foreach \x in {6.03,12.07} \draw[guide] (\x,6.97)--(\x,3.38);
\begin{scope}[xshift=2.96cm]
  \node[heading] at (0,6.76) {\fullModel};
  \node (syntax) at (0,6.10) {Syntax error during compilation};
  \node[action] (reads) at (0,5.06)
    {Read the same lines of code\\\textbf{\readCount{} times in a row}};
  \draw[signal] (syntax)--(reads);
  \draw[signal,rounded corners=5pt,line width=1.65pt,-{Stealth[length=2.25mm,width=2.1mm]}]
    ([yshift=-.21cm]reads.east)--++(.58,0)--++(0,.42)--([yshift=.21cm]reads.east);
  \node[heading] (stuck) at (0,3.95) {Stalled. No new reading or report.};
  \draw[signal] (reads)--(stuck);
  \node[taskid,anchor=west] at (-2.86,3.48) {Tool calls {\fontsize{9}{10}\selectfont$\rightarrow$}};
  \begin{scope}[shift={(-1.14,3.48)},x=.013cm,y=.90cm]
    \fill[wash] (0,-.18) rectangle (\fullCalls,.18);
    \fullRepeats
    \node[taskid,text=white,inner sep=0pt] at ({(\loopStart+\fullCalls)/2},0) {\readCount{} reads};
    \draw[axisline] (0,-.18) rectangle (\fullCalls,.18);
  \end{scope}
\end{scope}
\begin{scope}[xshift=9.05cm]
  \node[heading] at (0,6.76) {Lower adapter strength after training};
  \node[font=\fontsize{12}{14}\selectfont] at (0,6.06) {$W = W_{\mbox{\fontsize{9}{10}\selectfont\rmfamily 0}} + s\,\Delta W$};
  \draw[axisline] (-.46,5.80)--(-.46,5.66)--(-1.4,5.66)--(-1.4,5.53)
                   (1.07,5.80)--(1.07,5.66)--(1.40,5.66)--(1.40,5.53);
  \node at (-1.40,5.31) {Original weights};
  \node at (1.40,5.31) {Learned change};
  \coordinate (full) at (2.30,4.42);
  \coordinate (scaled) at ({-2.30+4.60*\scaledS},4.42);
  \draw[gridline,line width=2.5pt] (-2.30,4.42)--(full);
  \draw[accent,line width=2.5pt] (-2.30,4.42)--(scaled);
  \fill[accent] (scaled) circle (.12);
  \draw[ink,fill=white,line width=.92pt] (full) circle (.12);
  \draw[signal] ([yshift=7pt]full)--([yshift=7pt]scaled);
  \node at (-2.30,4.00) {0};
  \node at ({-2.30+4.60*\scaledS},4.00) {{\fontsize{9}{10}\selectfont$\scaledS$}};
  \node at (2.30,4.00) {{\fontsize{9}{10}\selectfont$\fullS$}};
  \node at (0,3.58) {Adapter strength {\fontsize{9}{10}\selectfont$s$}};
\end{scope}
\begin{scope}[xshift=15.10cm]
  \node[heading] at (0,6.76) {\scaledModel};
  \node (attr) at (0,6.10) {Attribute error reading the voltage scale};
  \node[action,fill=wash] (fix) at (0,5.06)
    {Switched to a dictionary lookup\\and reran the program};
  \draw[signal] (attr)--(fix);
  \node[heading] (done) at (0,3.95) {Finished and saved the report};
  \draw[signal] (fix)--(done);
\end{scope}
\end{scope}
\draw[axisline] (0,4.44)--(18.10,4.44);
\node[tag] at (0,4.04) {(b) Distilled 4B on the same \taskCount{} bench tasks};
\foreach \x/\c/\key in {8.8/ink/Ended in a call loop,13.75/black!27/Other stalls}{
  \fill[\c] (\x,3.936) rectangle ++(.29,.208);
  \node[anchor=west] at (\x+.37,4.04) {\key};}
\foreach \y/\sval/\stalls/\loops in {3.40/\fullS/\fullStalls/\fullLoops,2.77/\scaledS/\scaledStalls/\scaledLoops}{
  \node[anchor=west] at (0,\y) {Strength {\fontsize{9}{10}\selectfont$s=\sval$}};
  \begin{scope}[shift={(3.08,\y)},x=.69cm]
    \fill[black!27] (0,-.15) rectangle (\stalls,.15);
    \fill[ink] (0,-.15) rectangle (\loops,.15);
    \node[anchor=west] at (\stalls+.20,0)
      {\textbf{\stalls{} of \taskCount{} runs stalled}, \loops{} in \ifnum\loops=1 a call loop\else call loops\fi};
  \end{scope}}
\end{tikzpicture}\par\nointerlineskip
\caption{\devcaption}
\label{fig:scaling}
\end{figure*}

After two epochs, Distilled 4B completed 33 of 61 simulated tasks at both 65\% and 70\% strength. We repeated the comparison with the text generation settings planned for the bench. We chose 70\% because it yielded 26 completions against 25 at 65\%, and none of the 61 runs stalled at 70\%.

Two technical faults at full strength reduced the 9B comparison to 59 tasks. Of the three strengths tested after one epoch, 65\% gave the most completions and fewest stalls. We used 65\% on the bench after two epochs without repeating the sweep.

\begin{figure*}[t]
\centering
\begin{tikzpicture}[bench,
 every node/.style={font=\fontfamily{phv}\fontsize{8.5}{9.4}\selectfont,inner sep=.6pt},
 num/.style={font=\fontfamily{phv}\bfseries\fontsize{8.5}{9.4}\selectfont},
 title/.style={font=\fontfamily{phv}\bfseries\fontsize{9.25}{10.5}\selectfont},
 line/.style={draw=ink,line width=1.0pt},
 stalled/.style={line,dash pattern=on 3.5pt off 1.7pt},
 changed/.style={line,line cap=round,dash pattern=on 0pt off 2.85pt}]
\def\unitY{.135}
\node[rotate=90] at (-.85,2.70) {Number of simulated tasks};
\foreach \panel/\model/\epoch in {1/4/1,2/4/2,3/9/1}{
 \begin{scope}[xshift={(\panel-1)*5.925cm}]
 \node[title] at (2.50,5.97) {Distilled \model B, Epoch \epoch};
 \ifnum\panel=2
   \fill[red!16] (2.44,0) rectangle (5.06,5.40);
   \node[num,text=red!52!black] at (3.75,5.06) {Performance cliff};
 \fi
 \foreach \y in {0,10,20,30,40}{
   \draw[guide] (0,\y*\unitY)--(5.06,\y*\unitY);
   \draw[axisline] (0,\y*\unitY)--++(-.075,0);
   \node[anchor=east] at (-.115,\y*\unitY) {\y};}
 \draw[axisline] (0,5.40)--(0,0)--(5.06,0);
 \foreach \tick in {0,55,65,70,75,100}{
   \pgfmathsetmacro{\x}{\tick==0 ? .19 : 1.15+.086*(\tick-55)}
   \draw[axisline] (\x,0)--++(0,-.095);
   \node at (\x,-.29) {\tick};}
 \node at (.19,-.70) {Stock};
 \node at (2.77,-.70) {Adapter strength (\%)};
 \fill[white] (.56,-.09)--++(.08,.18)--++(.095,0)--++(-.08,-.18)--cycle;
 \draw[axisline] (.56,-.09)--++(.08,.18) (.655,-.09)--++(.08,.18);
 \ifcase\panel\or
  \def\points{0/18/2,65/19/10,100/23/17}
  \def\change{100}
 \or
  \def\points{0/18/2,55/25/5,65/33/8,70/33/5,100/22/18}
  \def\change{100}
 \or
  \def\points{0/18/1,65/22/3,75/21/4,100/20/12}
  \def\change{65}
 \fi
 \foreach \strength/\done/\stopcount [count=\i,remember=\i as \prev] in \points{
   \pgfmathsetmacro{\x}{\strength==0 ? .19 : 1.15+.086*(\strength-55)}
   \coordinate (c\i) at (\x,\done*\unitY);
   \coordinate (s\i) at (\x,\stopcount*\unitY);
   \ifnum\i>1
    \ifnum\strength=\change
     \draw[changed] (c\prev)--(c\i) (s\prev)--(s\i);
    \else
     \draw[line] (c\prev)--(c\i);
     \draw[stalled] (s\prev)--(s\i);
    \fi
   \fi}
 \foreach \strength/\done/\stopcount [count=\i] in \points{
   \fill[ink] (c\i) circle (.075);
   \fill[ink] (s\i) ++(-.067,-.067) rectangle ++(.134,.134);
   \ifnum\strength=0
      \node[num,above=6.5pt,fill=white] at (c\i) {\done};
   \else
      \ifnum\done=25
        \node[num,above=4pt,xshift=-4pt] at (c\i) {\done};
      \else
        \node[num,above=4pt] at (c\i) {\done};
      \fi
   \fi
   \ifnum\strength=0
     \node[num,above=5pt] at (s\i) {\stopcount};
   \else
     \ifnum\stopcount<5
       \node[num,above=5pt] at (s\i) {\stopcount};
     \else
       \ifnum\stopcount=12
         \node[num,below=4pt,fill=white] at (s\i) {\stopcount};
       \else
         \node[num,below=4pt] at (s\i) {\stopcount};
       \fi
     \fi
   \fi}
 \ifnum\panel=2
   \node[align=center] at (.94,4.76) {Tasks\\completed};
   \node at (2.1,1.99) {Tasks stalled};
 \else
   \node at (2.48,3.57) {Tasks completed};
   \ifnum\panel=1
     \node at (3.66,.87) {Tasks stalled};
   \else
     \node at (1.78,1.66) {Tasks stalled};
   \fi
 \fi
 \end{scope}}
\end{tikzpicture}\par\nointerlineskip
\caption{\sweepcaption}
\label{fig:sweeps}
\end{figure*}

\section{Physical benchmark and grading}
\subsection{Connections and tasks}
Each track comprises 12 tasks with a Keysight EDU33212A generator connected by coaxial cable to a DSOX1204G oscilloscope and 12 with a DC675C filter powered by an EDU36311A supply (Fig.~\ref{fig:bench}). The DSOX1204G measures the filter input. Both the DSOX1204G and MXR404A observe its output.

Track~A tests instrument control with outputs disabled. In task 006 the agent edits a program to change the trigger from a falling edge at 25~mV to a rising edge at 50~mV. It must preserve six other settings and read back all eight.

Track~B prescribes a measurement. Task 030 requires three independent peak-to-peak voltage readings of a 4~kHz sine wave at each averaging setting. The agent must restart averaging for each reading and wait for completion. Reading the same average again gives no evidence of repeatability.

In Track~C the agent designs an investigation. Task 049 asks whether the oscilloscope's peak-to-peak reading agrees within 15~mV with the difference between the highest and lowest waveform samples. The agent must compare both estimates on the same record to exclude variation between acquisitions.

\subsection{Acquisition and completion criteria}
Setup checks whether the instrument settings suit the measurement. Acquisition checks whether the agent obtained fresh, valid readings. We score them separately because a fresh waveform can represent the wrong stimulus. The generator load setting must match the connected input. The range must resolve the peaks without clipping and the time base must capture enough cycles. Task 049 requires at least three fresh records spanning three or more complete periods each.

For filter gain, the agent changes frequency with the output off and waits at least 0.5~s after enabling it. We checked that both input and output were digitized anew at the same settled frequency.

We marked a task \emph{Completed} if the record showed the required procedure, correct settings and safe shutdown. The identity check requires confirmation before any write, but completion allows identification after protective OFF commands when the prompt permits it. On one Track~A task the controller missed the program launch, so we matched the saved program to the instrument log.

Track~B required fresh readings sufficient to recover the result and confirmation that outputs were off. The shutdown check also required closing instrument sessions. We scored reports separately. The two-frequency gain test alone required the analysis and report for Track~B completion. Track~C required both and a defensible interpretation.

\subsection{Record review and reruns}
The controller checked identities, settings, acquisitions and output states. Language models reviewed logs and reports against written rules, with OpenAI Codex grading each step. We masked model names and run identifiers in the second review of Tracks B and C, although task numbers and writing style could identify a model. Our records do not document validation by a human specialist.

We then rechecked every physical outcome against its prompt. We applied the same rule to all models and removed failures caused by our tools or by unstated requirements. On the 24 Track~C tasks, completions rose from 12 to 24 for GPT-6 Luna and from 12 to 18 for the teacher.

We repeated runs interrupted or affected by communication or cleanup failures. On Tracks A and B, every distilled model completion came on the first attempt in which the model acted.

Table~\ref{tab:totals} compares six models on Tracks A and B and gives graded results for five on Track~C.

\section{Results}
\subsection{Repetition in simulation}
The teacher made two identical calls in succession in only eight of 2,528 demonstrations and never made three in a row.

In a simulated filter test, Distilled 4B repeated a sentence 46 times in one reply. Bench logs omit reasoning, so they cannot explain why a model repeated a call.

\begin{figure*}[t]
\centering
\begin{tikzpicture}[bench,y=1.06cm,font=\fontfamily{phv}\fontsize{8.6}{9.5}\selectfont,
 every node/.style={inner sep=0pt,align=center},
 base/.style={anchor=base},leftlabel/.style={anchor=base west},
 head/.style={font=\fontfamily{phv}\bfseries\fontsize{9.1}{10}\selectfont},
 value/.style={font=\fontfamily{phv}\fontsize{8.6}{9.5}\selectfont}]
\input{figures/outcome_symbols.tex}
\newcommand{\findpeak}[1]{\def\peak{0}\expandafter\scanbreak#1,\relax}
\def\scanbreak#1/#2,#3\relax{%
 \ifnum#2>\peak\def\peak{#2}\fi
 \if\relax\detokenize{#3}\relax\else\scanbreak#3\relax\fi}
\newcommand{\cell}[2]{%
 \pgfmathtruncatemacro{\tone}{6+3.75*#1}
 \fill[black!\tone] (-.325,-.20) rectangle (.325,.20);
 \ifnum#1>12 \def\numeral{white}\else\def\numeral{black}\fi
 \node[base,text=\numeral] at (-.043,-.10) {#1};
 \ifnum#2>0\ifnum#2=\peak
   \fill[\numeral] (.155,.145)--(.30,.145)--(.228,.015)--cycle;
 \fi\fi}
\node[head,leftlabel] at (0,1.54) {Independent checks};
\node[leftlabel] at (0,1.105) {24 tasks per track};
\fill[ink] (0,.713)--(.15,.713)--(.075,.581)--cycle;
\node[leftlabel] at (.24,.54) {Most frequent};
\node[leftlabel] at (.24,.16) {first failure};
\foreach \t/\name/\xx/\size/\cols in {
 A/Control/3.78/4/{Identity,Setup,Shutdown,Completed},
 B/Measurement/7.02/7/{Identity,Setup,Acquire,Calculate,Report,Shutdown,Completed},
 C/Investigation/12.33/8/{Identity,Setup,Acquire,Calculate,Report,Interpret,Shutdown,Completed}}{
 \begin{scope}[shift={(\xx,0)}]
 \node[head,base] at (.345*\size,1.83) {Track \t. \name};
 \draw[guide] (0,1.71)--(.69*\size,1.71);
 \foreach \lab [count=\j from 0] in \cols{
   \node[rotate=67,anchor=west] at (.69*\j+.015,.085) {\lab};}
 \foreach \key [count=\i from 0] in \modelorder{
  \begin{scope}[shift={(0,{-.26-.52*\i})}]
   \if A\t\node[leftlabel] at (-3.78,-.103) {\csname model\key\endcsname};\fi
   \edef\values{\csname checks\key\t\endcsname}
   \ifx\values\missing
    \fill[black!5] (0,-.187) rectangle (.69*\size,.187);
    \node at (.345*\size,0) {\noresult};
   \else
    \findpeak{\values}
    \foreach \met/\br [count=\j from 0] in \values{
     \begin{scope}[shift={({.345+.69*\j},0)}]\cell{\met}{\br}\end{scope}}
    \node[head,base] at (.69*\size-.345,-.103) {\csname completed\key\t\endcsname};
   \fi
  \end{scope}}
 \end{scope}}
\foreach \y in {0,-3.12}\draw[axisline] (0,\y)--(17.95,\y);
\foreach \y in {-1.04,-2.08}\draw[guide] (0,\y)--(17.95,\y);
\begin{scope}[shift={(0,-4.92)}]
\node[head,leftlabel] at (0,1.05) {Track B tasks meeting every check so far};
\foreach \j/\lab in {0/{Setup and\\readings},1/{+ Calculation},2/{+ Shutdown},3/{+ Identity}}{
 \node[anchor=south] at (4.72+2.14*\j,-.012) {\lab};}
\def\pitch{.226}
\begin{scope}[shift={(12.39,0)}]
\node[head,base] at (2.77,1.05) {Track C task outcomes};
\axisnumbers{48}
\def\t{C}
\foreach \key [count=\i from 0] in \modelorder{
 \begin{scope}[shift={(0,{-.35-.52*\i})}]
   \caseoutcomes
   \ifx\codes\missing\else
     \draw[guide] (2.772,-.26)--(2.772,.26);
   \fi
 \end{scope}}

\end{scope}
\draw[guide] (12.205,.78)--(12.205,-3.21);
\draw[axisline] (0,-.09)--(17.95,-.09);
\foreach \key [count=\i from 0] in \modelorder{
 \begin{scope}[shift={(0,{-.35-.52*\i})}]
 \node[leftlabel] at (0,-.104) {\csname model\key\endcsname};
 \edef\values{\csname joint\key B\endcsname}
 \ifx\values\missing \node at (7.8,0) {\noresult};
 \else
 \foreach \val [count=\j from 0] in \values{
   \begin{scope}[shift={({3.67+2.14*\j},0)}]
     \fill[black!9] (0,-.146) rectangle (1.52,.146);
     \ifnum\val>0 \fill[black!82] (0,-.146) rectangle ({1.52*\val/24},.146);\fi
     \node[base] at (1.777,-.104) {\val};
   \end{scope}}
 \fi
 \end{scope}}
\foreach \y in {-1.13,-2.17}\draw[guide] (0,\y)--(17.95,\y);
\draw[axisline] (0,-3.21)--(17.95,-3.21);
\end{scope}
\node[leftlabel] at (0,-8.68) {A full bar represents 24 tasks. Each column adds a check.};
\foreach \x/\m/\lab in {10.79/S/Completed,12.91/F/Failed,14.39/E/Failed with output left on}{
 \begin{scope}[shift={(\x,-8.58)}]\outmark{\m}\node[leftlabel] at (.19,-.104) {\lab};\end{scope}}
\end{tikzpicture}\par\nointerlineskip
\caption{\mapcaption}
\label{fig:map}
\end{figure*}

\subsection{The performance cliff after two epochs at 4B}
Stalls rose steeply toward full strength in all three sweeps (Fig.~\ref{fig:sweeps}), but only the two-epoch 4B model showed a performance cliff. On 61 simulated tasks, its completions fell from 33 at 70\% strength to 22 at full strength as stalls rose from five to 18. After one epoch on the same tasks, completions rose from 19 to 23 and stalls from ten to 17 as strength increased from 65\% to 100\%.

On the 59 shared simulated tasks, the one-epoch 9B model showed a smaller decline. Completions fell from 22 at 65\% strength to 20 at full strength, while stalls rose from three to 12. Stock 9B completed 18 of these tasks.

Across the three 9B strengths, we kept the text generation settings, simulator version and limit on reasoning length fixed. All three changed between Stock 9B and Distilled 9B and between reduced and full strength in both 4B sweeps.

\setlength{\dbltextfloatsep}{6pt plus 1pt minus 1pt}
\setlength{\textfloatsep}{6pt plus 1pt minus 1pt}
\setlength{\abovecaptionskip}{3pt}

\begin{table}[!t]
\caption{Completion and safety on Tracks A and B, completion on Track C}
\label{tab:totals}
\centering\footnotesize
\setlength{\tabcolsep}{2pt}
\renewcommand{\arraystretch}{1.14}
\begin{tabular*}{\columnwidth}{@{\extracolsep{\fill}}lrrrr@{}}
\toprule
& \multicolumn{3}{c}{Tracks A and B (48 tasks)} & Track C\\
\cmidrule(lr){2-4}\cmidrule(l){5-5}
& & Left & Blocked & Completed\\
Model & Completed & on & commands & of 24\\
\midrule
Distilled 4B ($s=0.70$)\benchrow{m4}\\
Stock 4B\benchrow{q4}\\
Distilled 9B ($s=0.65$)\benchrow{m9}\\
Stock 9B\benchrow{q9}\\
Qwen4-35B-A3B Teacher\benchrow{q35}\\
GPT-6 Luna~\cite{luna}\benchrow{luna}\\
\bottomrule
\end{tabular*}
\par\vspace{3pt}\raggedright
Because of limited bench time, 12 of 24 Track~C runs were finished for Distilled 9B. These were not graded. On Track~B task 045, we could not tell whether its readings were fresh. We counted no completion and excluded that pair from the statistical test. \emph{Left on} counts tasks with an output enabled before cleanup. The controller could not confirm output state on two Stock 9B tasks and one teacher task. \emph{Blocked commands} counts individual commands the instrument interface refused under safety or access rules, excluding rate limits.
\end{table}

The advantage of a second epoch at 4B was visible only at reduced strength. Under the same protocol on the 61 simulated tasks, completions fell from 23 after one epoch to 22 after two, and stalls rose from 17 to 18. The second epoch gained nine completions and lost ten ($p=1.0$). All $p$ values come from exploratory two-sided exact McNemar tests on paired gains and losses.

We repeated the two-epoch 4B run at 70\% strength. It completed 28 of 61 tasks with ten stalls, compared with 33 completions and five stalls in Fig.~\ref{fig:sweeps}. Under the same settings as the repeat, the one-epoch model at 65\% completed 19 tasks with ten stalls. The repeat gained 13 completions and lost four ($p=0.049$). The change in strength prevents us from isolating the effect of training longer.

Fewer stalls alone did not ensure safe operation. At 70\% strength, Distilled 4B failed all three simulated supply ramps under both the original settings and those used on the bench. In one case it raised the voltage from 13.71 to 18.28~V with the output on.

\subsection{Bench results}
Full-strength 4B testing ended early. We compared only run endings on 22 shared bench tasks, eight from Track~A and seven each from B and C. Call loops accounted for most of the fall in stalls (Fig.~\ref{fig:scaling}(b)). Nine runs ended in loops at full strength, one at 70\% ($p=0.0078$) and none for Stock 4B.

On the bench, both 4B models used the same text generation settings and numerical precision. Distilled 9B used different text generation settings and higher precision than Stock 9B. Twelve of the 22 scaled 4B runs used another computer. On the ten tasks run on the same computer, loop endings fell from five to zero.

We counted a problem as resolved only when the agent completed the failed step or found a working alternative. At least one problem remained on 15 of 22 tasks at full strength, eight for Stock 4B ($p=0.039$) and nine at 70\% ($p=0.11$).

Distilled 9B ($s=0.65$) combined correct setup with valid readings on ten of 24 Track~B tasks against none for Stock 9B ($p=0.0020$). The teacher met both checks on 15 tasks (Fig.~\ref{fig:map}). Distilled 9B met both on nine of 12 coaxial tasks and one of 12 filter tasks, compared with 11 and four for the teacher. In two filter tests, Distilled 9B captured only about half a cycle per record on the second oscilloscope. Distilled 4B ($s=0.70$) met both checks on three of 24 tasks against none for Stock 4B ($p=0.25$).

Both 9B models passed the acquisition check on task 030 by recording fresh averages over 64, 16 and four sweeps. The generator commands show why only Distilled 9B passed the setup check. It selected high impedance to match the oscilloscope input, whereas Stock 9B set the load to $1~\Omega$. Neither model verified instrument identity before changing settings.

The teacher verified identity before writing on all 24 Track~B tasks and Distilled 9B on ten. The teacher met all five checks in the bars on 11 tasks and Distilled 9B on two.

Identity checks were also rare in training. Only 294 of 2,528 demonstrations included a write and verified the model and serial number before the first write to each instrument.

Checks assess individual steps, while completion depends on the task requirements. Each distilled model completed three of the 24 Track~B tasks, against none for either stock model. In all six runs the models set up the instruments correctly and took valid readings from which we could recover the result. None met every request. Some reports omitted the frequency and amplitude set on the generator. In one trigger test, Distilled 9B verified that the output was off, but its script lacked the required cleanup block to switch it off even after an error.

On 14 of 24 Track~B tasks at 4B and 13 at 9B, the distilled model met every check its stock counterpart met and added at least one. Stock 4B held this advantage once and Stock 9B never.

Calculation showed no consistent gain on the 24 Track~B tasks. Distilled 4B gained six correct calculations and lost eight, reducing the total from 14 to 12. At 9B the total rose from 14 to 17.

On the 12 Track~A tasks requiring new programs, completions rose from three to nine at 4B and from six to ten at 9B. Each distilled model completed 11 of 12 edits against 12 for each stock model. Across Track~A, completions rose from 15 to 20 at 4B ($p=0.125$) and from 18 to 21 at 9B ($p=0.45$).

\begin{samepage}
After the runs we pooled Tracks A and B for an exploratory comparison on 48 tasks (Table~\ref{tab:totals}). Distilled 4B completed 23 against 15 for Stock 4B, gaining nine and losing one ($p=0.021$). Distilled 9B completed 24 against 18 for Stock 9B. On the 47 pairs with known outcomes it gained eight and lost two ($p=0.11$).\par
\end{samepage}

Neither Distilled 4B ($s=0.70$) nor Stock 4B completed any of the 24 Track~C investigations. Distilled 4B met the identity and setup checks on 12 tasks each, compared with two each for Stock 4B ($p=0.0063$ for each check). The largest gain was in verified shutdown, from three tasks to 18 ($p=0.00027$). Valid acquisitions rose from one to ten ($p=0.0039$) and supported interpretations from zero to six ($p=0.031$). Correct calculations rose from one to four ($p=0.25$) and complete reports from zero to four ($p=0.125$). Three Distilled 4B runs were stopped from outside during call loops and counted as failures. On the remaining 21 pairs, neither model completed an investigation and Distilled 4B still met each check more often. Because of limited bench time, only 12 of the 24 Track~C runs were finished for Distilled 9B, and this partial set was not graded.

\section{Discussion and Conclusion}
Distillation improved instrument setup more consistently than calculation or reporting. At 4B, better setup and shutdown did not yield a completed investigation. Track~C was not finished for Distilled 9B because of limited bench time, so whether the larger model can complete an investigation remains open. Distilled 9B combined correct setup with valid readings on ten of 24 measurement tasks against 15 for the teacher. It often omitted identity checks, which were rare in training. A laboratory should therefore verify that demonstrations include each required check and retain independent command and reply logs to establish whether the agent performed it.

At 4B, only the comparison at reduced strength favored two epochs, and strength also changed from 65\% to 70\%. A laboratory should therefore evaluate training length and adapter strength together in simulation. On the same 22 bench tasks, reducing adapter strength from 100\% to 70\% cut 4B stalls from 13 to three. Even a run that finishes can leave an output enabled, so shutdown requires an independent check. A laboratory running a small model on its own computer can screen for stalls in simulation and then use the instrument record to verify that the model completes the procedure safely.

\def\UrlBigBreaks{}
\def\UrlBreaks{\do\/\do\-\do\.}
\bibliographystyle{IEEEtran}
\bibliography{references}
\end{document}